\documentclass{bvm}
\begin{document}
% Anonymous author-review draft. Replace the 0000 prefix with the assigned paper ID.
% Evidence and responses to the author's comments are recorded outside the submission files.
\selectlanguage{english}
\newcommand{\bvmDinoCell}[2]{#1 (#2)}
\title{Gated Fusion of DINOv3 and Radiomics for Clear Cell Renal Carcinoma Classification}
\titlerunning{Gated DINOv3 and Radiomics Fusion}
\author{Yuan Liang\inst{1,3}, Sourav Bhattacharjee\inst{2}, and Abraham Campbell\inst{3}}
\authorrunning{Liang et al.}
\institute{\inst{1}Research Ireland Centre for Research Training in Machine Learning\\
\inst{2}School of Veterinary Medicine, University College Dublin, Dublin, Ireland\\
\inst{3}School of Computer Science, University College Dublin, Dublin, Ireland}
\email{yuan.liang@ucdconnect.ie}
\maketitle

\begin{abstract}
We evaluated patient-specific gated fusion of frozen DINOv3 features and radiomics for distinguishing clear cell renal cell carcinoma from other renal histologies on CT. A KiTS23-derived cohort of 396 patients provided training, validation and internal test sets of 237, 99 and 60 patients, with 111 external patients. Modality weights combined 32 image components and 73 radiomic features before classification. Gated fusion and a matched concatenation comparator used equal tuning budgets and eight seeds. DINOv3+R gated fusion achieved a mean area under the receiver operating characteristic curve (AUC) of 0.779 internally and 0.862 externally, compared with 0.685 and 0.761 for DINOv3 alone. Concatenation achieved 0.775 and 0.865. Radiomics-only logistic regression achieved 0.751 and 0.860. Other comparators included RadioDINO and a frozen three-dimensional ResNet18. Across backbones and cohorts, gating produced small changes of mixed direction relative to concatenation. Permutation and attribution analyses indicated substantial radiomics dependence. Adding radiomics improved discrimination in terms of AUC point estimates and supported model interpretability.
\end{abstract}

\section{Introduction}
Renal tumor histology underpins diagnosis and clinical characterization~\cite{0000-who2022}. Clear cell renal cell carcinoma (ccRCC) is the predominant RCC subtype, although stage, grade and performance status remain important prognostic determinants~\cite{0000-patard}. Overlapping CT enhancement patterns complicate noninvasive subtyping~\cite{0000-kim-ct}. Intensity and texture measurements capture tumor appearance beyond visual descriptors, with reported differences between clear cell and papillary tumors~\cite{0000-deng-texture}.

Radiomics describes intensity, shape and texture through predefined measurements~\cite{0000-pyradiomics,0000-ibsi}. Self-supervised visual models instead learn representations from large image collections. DINOv3 provides transferable image and dense features from web-image pretraining~\cite{0000-dinov3}, while RadioDINO learns radiological representations from RadImageNet~\cite{0000-radiodino}. Freezing these encoders allows compact classifiers to be trained without updating pretrained parameters. On renal CT, the value of fusion needs to be established against image-only and radiomics-only comparators.

We compare patient-specific gated fusion of DINOv3 and radiomics with concatenation, image-only models and radiomics-only logistic regression. RadioDINO and frozen three-dimensional (3D) features provide additional comparators. Permutation and attribution analyses examine how the gated model uses its inputs.

\section{Materials and methods}
\subsection{Data and prediction task}
The internal cohort comprised 396 patients from KiTS23~\cite{0000-kits21,0000-kits23}, partitioned at patient level into 237 training (168 ccRCC), 99 validation (70 ccRCC) and 60 test patients (42 ccRCC). The binary target was ccRCC versus the other included histologies, including papillary and chromophobe RCC, clear cell papillary tumors, transitional cell carcinoma and other diagnoses. Supplied histological labels were used. Tumor masks were STAPLE consensus masks~\cite{0000-staple} where available, otherwise the first available annotation.

The external cohort contained 111 distinct patients, including 85 with ccRCC (76.6\%). It combined RCC-AID version 2.0.0~\cite{0000-rccaid-paper,0000-rccaid-data} with additional TCGA-KIRC CT cases using the BAMF AIMI segmentation resource~\cite{0000-bamf-aimi}. The images derive from TCGA-KIRC, TCGA-KIRP and TCGA-KICH~\cite{0000-tcga-kirc,0000-tcga-kirp,0000-tcga-kich}, hosted by The Cancer Imaging Archive~\cite{0000-tcia}. Existing tumor segmentations were used throughout.

\subsection{Image representations and radiomics}
CT volumes had been resampled to 1\,mm isotropic spacing in right-anterior-superior orientation and clipped to $[-150,200]$ HU. A cube centered on the tumor bounding box used the largest tumor extent plus a 10\,mm margin on each side. Twenty-four axial locations were sampled at equally spaced bin midpoints across the tumor extent. Full-field crops were resliced to $448\times448$ pixels with linear interpolation. Encoder preprocessing mapped the fixed interval $[-200,300]$ HU to $[0,1]$, replicated grayscale into three channels and applied ImageNet channel normalization. This mapping did not restore values removed by the earlier clipping. The $224\times224$ inputs were obtained by bicubic resizing with antialiasing and no center crop. Masks used nearest-neighbor interpolation.

DINOv3 ViT-B/16 and RadioDINO-B/16 yielded 768-dimensional descriptors, whereas RadioDINO-S/16 yielded 384. Input size was 448 pixels for DINOv3 and 224 for both RadioDINO models. DINOv3 and RadioDINO-S used last-layer patch descriptors averaged with valid CT area weights, excluding padding, CLS and register tokens. RadioDINO-B used its last-layer CLS descriptor. Patch pooling covered the valid crop context, including peritumoral tissue. These backbone-specific input settings followed earlier validation-based selection. All pretrained parameters were frozen, with encoders in evaluation mode and no data augmentation.

\begin{SCfigure}[10][b]
\centering
\includegraphics[width=72mm]{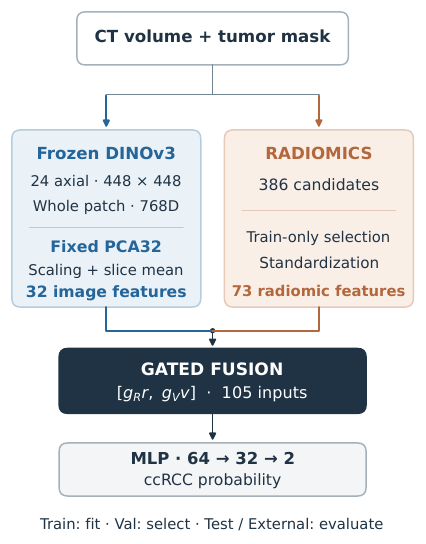}
\caption{Fusion of DINOv3 and radiomics. The gate weights the 73 radiomic and 32 image features for each patient before classification. The concatenation comparator uses the same inputs without gating. PCA, feature selection and scaling use training data only. Validation selects the classifier configuration and epoch.}
\label{0000-fig-workflow}
\altText{A top-to-bottom workflow starts with CT and tumor masks, splits into parallel frozen DINOv3 and radiomics branches, and rejoins at the gating module. Fixed PCA, component scaling and slice averaging yield 32 image features. Training-only selection yields 73 radiomic features. Patient-specific modality gates weight the radiomic and image vectors, which form 105 classifier inputs.}
\end{SCfigure}

Fixed principal component analysis (PCA) reduced image descriptors to 32 components, followed by training-set component standardization. Several PCA dimensionalities were compared during model development. The 32-component representation achieved the best performance among the tested settings and was therefore used for all 2D backbones. PCA was fitted to unstandardized training descriptors only, using three-plane descriptors for DINOv3 and axial descriptors for RadioDINO. It was neither whitened nor refitted during classifier training. Equal averaging over valid axial slices yielded one 32-dimensional image vector per patient (Fig.~\ref{0000-fig-workflow}).

PyRadiomics 3.0.1~\cite{0000-pyradiomics}, with feature definitions largely aligned with the Image Biomarker Standardization Initiative (IBSI)~\cite{0000-ibsi}, extracted 386 candidates from original images and Laplacian-of-Gaussian (LoG) images at $\sigma=1,2,3$\,mm, using a 25-HU bin width. Shape features used the original mask. Selection and scaling used training patients only. Features required an intraclass correlation coefficient ICC(3,1)$\geq0.75$ across three annotations in 160 training patients and a median absolute deviation at or above the training 20th percentile. Pearson redundancy pruning at $|r|>0.95$ preceded average-linkage clustering with distance $1-|r|$ and cut height 0.2. The feature with greatest median absolute deviation represented each cluster. The resulting 73 features were standardized using training means and standard deviations and are denoted by R.

\subsection{Gated fusion, comparators and training}
The DINOv3+R gated model learned patient-specific weights for the radiomic vector $r\in\mathbb{R}^{73}$ and image vector $v\in\mathbb{R}^{32}$. Its two modality gates were
\begin{equation}
g=2\,\mathrm{sigmoid}(W[r,v]+b),\qquad z=[g_Rr,g_Vv],
\label{0000-eq-gate}
\end{equation}
where $W\in\mathbb{R}^{2\times105}$ and $b\in\mathbb{R}^{2}$. Both were initialized to zero, giving unit weights initially. The weighted vector $z$ in Eq.~\ref{0000-eq-gate} entered a multilayer perceptron (MLP) with hidden layers of 64 and 32 units, GELU activations, dropout and two output logits.

Concatenation passed $[r,v]$ directly to the same MLP. Gating added 212 parameters, increasing the trainable count from 8,930 to 9,142. Both heads shared inputs, preprocessing, classifier initialization and batch order per seed. Both RadioDINO backbones used these heads, and each 2D backbone had an image-only arm.

A frozen MedicalNet ResNet18~\cite{0000-med3d} provided a 3D comparator. The same contextual cube was resized to $128^3$ voxels, mapped to $[-1,1]$ using the fixed HU interval, and encoded into 512 globally averaged features. These were standardized on training patients without PCA and classified alone or concatenated with R using the same hidden layers.

Neural classifiers used AdamW, class-weighted cross-entropy, batch size 16, gradient clipping at norm 1 and early stopping. The earliest epoch attaining the highest validation AUC was retained. Three profiles specified learning rate, weight decay and dropout: $(10^{-3},0,0.1)$, $(3\times10^{-4},0,0.1)$ and $(3\times10^{-4},10^{-3},0.3)$. Each arm selected one shared profile by mean best validation AUC across eight seeds. Ties favored the earlier profile. No model was refitted on combined training and validation data.

The traditional R-only comparator was class-balanced, L2-regularized logistic regression (LR). Validation selected the inverse regularization strength from $C\in\{0.001,0.01,0.1,1,10,100\}$. This deterministic fit was evaluated once.

\subsection{Evaluation and explanations}
Area under the receiver operating characteristic curve (AUC) was the primary metric on the internal test and external cohorts. Non-interpolated average precision (AP), with ccRCC as the positive class, was a secondary metric for the three DINOv3 arms and R-only LR. All models retained their validation-AUC-selected configurations. Neural metrics were calculated per model and averaged across all eight seeds. AUC is reported with percentile 95\% confidence intervals (CIs) from 10,000 class-stratified patient bootstrap samples~\cite{0000-bootstrap-roc}, shared across seeds and models. These CIs condition on the fitted models and cohort class proportions. AP is reported as point estimates. Comparisons are descriptive.

Input dependence of the DINOv3+R gated model was measured by the AUC decrease after 100 patient-level permutations per group~\cite{0000-permutation}. Groups comprised the entire image vector, the entire radiomics vector and radiomics clusters defined on training data by complete-linkage clustering at $1-|\rho_{\mathrm{Spearman}}|=0.2$. Radiomic attributions used permutation-based Shapley additive explanations (SHAP)~\cite{0000-shap} and integrated gradients (IG)~\cite{0000-ig} to explain the output logit difference with image inputs held fixed. Gates were recomputed for every perturbed input, and IG differentiated through both gates and classifier. Both methods used the same 32 class-proportional training reference patients. SHAP used 32 permutations in each of two replicates. IG used Gauss--Legendre quadrature with 64 and 128 nodes, increasing to 512 for convergence. Additivity and completeness were checked. Mean absolute attributions and their Spearman rank agreement were summarized across all eight models.

\section{Results}
\subsection{Fusion performance}
Table~\ref{0000-tab-performance} compares AUC across models. DINOv3+R gated fusion had the highest internal point estimate (0.779), while its concatenation comparator had the highest external estimate (0.865). Adding radiomics increased the point estimates for every evaluated backbone in both cohorts.

\begin{table}[t]
\caption{AUC (95\% patient-bootstrap CI) on the internal test and external cohorts. Neural estimates are means across all eight seeds. The highest mean internal test AUC is shown in bold. LR is a deterministic fit. R denotes radiomics.}
\label{0000-tab-performance}
\centering
\small
\renewcommand{\arraystretch}{1.2}
\begin{tabular*}{\textwidth}{@{\extracolsep{\fill}}lcc@{}}
\hline
Model & Internal test ($n=60$) & External ($n=111$) \\
\hline
DINOv3 & \bvmDinoCell{0.685}{0.550--0.809} & \bvmDinoCell{0.761}{0.650--0.858} \\
\textbf{DINOv3+R (gated)} & \textbf{\bvmDinoCell{0.779}{0.641--0.897}} & \bvmDinoCell{0.862}{0.786--0.927} \\
DINOv3+R (concat) & \bvmDinoCell{0.775}{0.633--0.897} & \bvmDinoCell{0.865}{0.790--0.929} \\
\noalign{\vskip 3pt}
RadioDINO-S & \bvmDinoCell{0.605}{0.476--0.727} & \bvmDinoCell{0.779}{0.690--0.854} \\
RadioDINO-S+R (gated) & \bvmDinoCell{0.765}{0.612--0.896} & \bvmDinoCell{0.857}{0.781--0.921} \\
RadioDINO-S+R (concat) & \bvmDinoCell{0.761}{0.603--0.897} & \bvmDinoCell{0.860}{0.785--0.924} \\
\noalign{\vskip 3pt}
RadioDINO-B & \bvmDinoCell{0.619}{0.482--0.751} & \bvmDinoCell{0.718}{0.620--0.807} \\
RadioDINO-B+R (gated) & \bvmDinoCell{0.763}{0.611--0.895} & \bvmDinoCell{0.847}{0.774--0.911} \\
RadioDINO-B+R (concat) & \bvmDinoCell{0.765}{0.611--0.898} & \bvmDinoCell{0.846}{0.771--0.911} \\
\noalign{\vskip 3pt}
3D ResNet18 & \bvmDinoCell{0.591}{0.459--0.720} & \bvmDinoCell{0.619}{0.521--0.714} \\
3D ResNet18+R & \bvmDinoCell{0.693}{0.538--0.834} & \bvmDinoCell{0.762}{0.666--0.849} \\
\noalign{\vskip 3pt}
R-only LR & \bvmDinoCell{0.751}{0.590--0.893} & \bvmDinoCell{0.860}{0.781--0.928} \\
\hline
\end{tabular*}
\end{table}

Gating changed mean AUC by at most 0.004 relative to concatenation, with mixed directions across backbones and cohorts. Validation selected the first of three profiles for every concatenation and gated arm.

As a secondary metric, internal AP was 0.876 for gated DINOv3+R, 0.854 for image-only DINOv3, 0.872 for concatenation and 0.842 for R-only LR. External APs in the same order were 0.956, 0.903, 0.958 and 0.956. AP depends on class proportions, with ccRCC accounting for 70.0\% internally and 76.6\% externally.

\subsection{Modality dependence and radiomic attributions}
\begin{figure}[t]
\centering
\includegraphics[width=\textwidth]{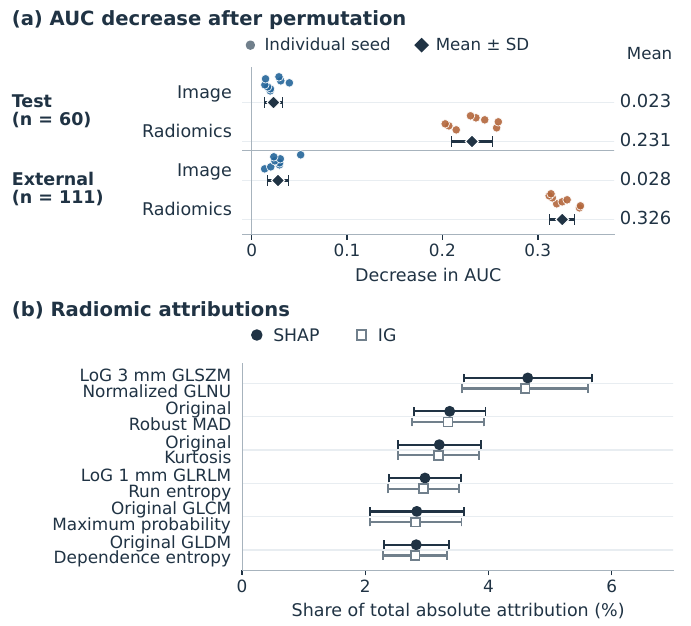}
\caption{Explanations of DINOv3+R gated fusion across eight seeds. (a) Small points show each seed's mean AUC decrease over 100 permutations. Diamonds show the mean across seeds. (b) Top six test features by SHAP, also shown for IG. For each method and seed, mean absolute attributions across patients are expressed as percentages of the total over all 73 features, then averaged across seeds. All whiskers show sample SD across seeds. GLNU: gray-level non-uniformity, MAD: mean absolute deviation, LoG: Laplacian of Gaussian.}
\label{0000-fig-explanations}
\altText{The upper panel has separate image and radiomics rows for the test and external cohorts. Each row shows eight seed points above a black mean diamond with SD whiskers. Mean AUC decreases are 0.023 and 0.231 for image and radiomics on test, and 0.028 and 0.326 externally. The lower panel shows aligned SHAP and IG rankings for six radiomic features, measured as percentages of the total mean absolute attribution over all 73 features. Whiskers show variation across seeds.}
\end{figure}

In the gated model, radiomics permutation reduced AUC much more than image permutation in both cohorts (Fig.~\ref{0000-fig-explanations}a). SHAP and IG produced closely aligned radiomic rankings, with mean Spearman correlations of 0.999 on both cohorts. Normalized gray-level non-uniformity from the 3-mm LoG image was the highest-ranked displayed test feature (Fig.~\ref{0000-fig-explanations}b). Derived from the gray-level size-zone matrix, it summarizes how connected-region counts are distributed across gray levels in the filtered image~\cite{0000-pyradiomics,0000-ibsi}.

\section{Discussion}
Adding radiomics improved discrimination in terms of AUC point estimates across backbones and cohorts. For DINOv3, secondary AP point estimates were also higher for both fusion heads than for the image-only model. Gating produced small changes of mixed direction relative to concatenation, so these results do not establish a consistent benefit from adaptive weighting.

The radiomics branch supported model interpretability through quantitative tumor descriptors. Modality permutation quantified the gated model's greater dependence on radiomics (Fig.~\ref{0000-fig-explanations}a), while concordant SHAP and IG rankings linked predictions to intensity and texture measurements (Fig.~\ref{0000-fig-explanations}b). The close external point estimates of R-only LR and DINOv3+R highlight the importance of radiomics-only comparators.

The small internal test cohort and earlier examination of held-out cohorts limit the strength of these comparisons. Bootstrap intervals omit training and validation-selection uncertainty. CT acquisition, phase and cohort construction may affect transfer.

\begin{acknowledgement}
The results published here are in whole or in part based upon data generated by the TCGA Research Network: \url{http://cancergenome.nih.gov/}.
\end{acknowledgement}

\printbibliography
\end{document}